\documentclass[10pt,twocolumn,letterpaper]{article}

\usepackage[pagenumbers]{cvpr} 

\graphicspath{{figures/}}

\usepackage{pifont}
\usepackage{tabularx}

\newcolumntype{Y}{>{\centering\arraybackslash}X}

\newcommand{\cmark}{\ding{51}}
\newcommand{\xmark}{\ding{55}}
\newcommand{\nmark}{\textemdash}

\definecolor{cvprblue}{rgb}{0.21,0.49,0.74}
\usepackage[pagebackref,breaklinks,colorlinks,allcolors=cvprblue]{hyperref}

\def\confName{CVPR}
\def\confYear{2027}

\title{LiRA-Bench: Fine-Grained Evaluation of Lighting Robustness and Augmentation for Robotic Manipulation}

\author{
Jinghao Sun \quad
Ang Li\quad
Guanbo Wu\\
Fei Zhu\quad
Guoping Wang\quad
Meng Gai\quad
Sheng Li\thanks{Corresponding author.}\\
Peking University, Beijing, China\\
{\tt\small
pkusjh@stu.pku.edu.cn\quad
lisheng@pku.edu.cn
}
}

\begin{document}
\maketitle
\begin{abstract}
Existing robotic manipulation benchmarks typically treat illumination as a coarse distribution shift, obscuring factor-specific failures and the targeted benefits of training-time lighting augmentation. We introduce LiRA-Bench, a fine-grained benchmark for illumination robustness in robotic manipulation. It covers 7 tasks, 31 single-factor appearance dimensions, 9 compound lighting conditions, and 3 severity levels. Its two-stage protocol evaluates policy robustness to lighting variations and the success-rate gains from lighting augmentation under matched training budgets. Experiments reveal strong factor and task dependence: changes in spatial lighting structure, such as shadows, highlights, and light direction, generally cause greater degradation than global brightness changes, while sensitivity to color depends on task semantics. Augmentation gains are likewise factor- and task-specific. Comparisons with coarse lighting scores further show that aggregation can mask severe factor-level failures and localized success-rate gains under perturbed lighting. LiRA-Bench provides a reproducible standard for diagnosing illumination-induced failures and evaluating lighting augmentation methods.
\end{abstract}    
\section{Introduction}
\label{sec:introduction}

\begin{figure*}[t]
  \centering
  \includegraphics[width=\textwidth]{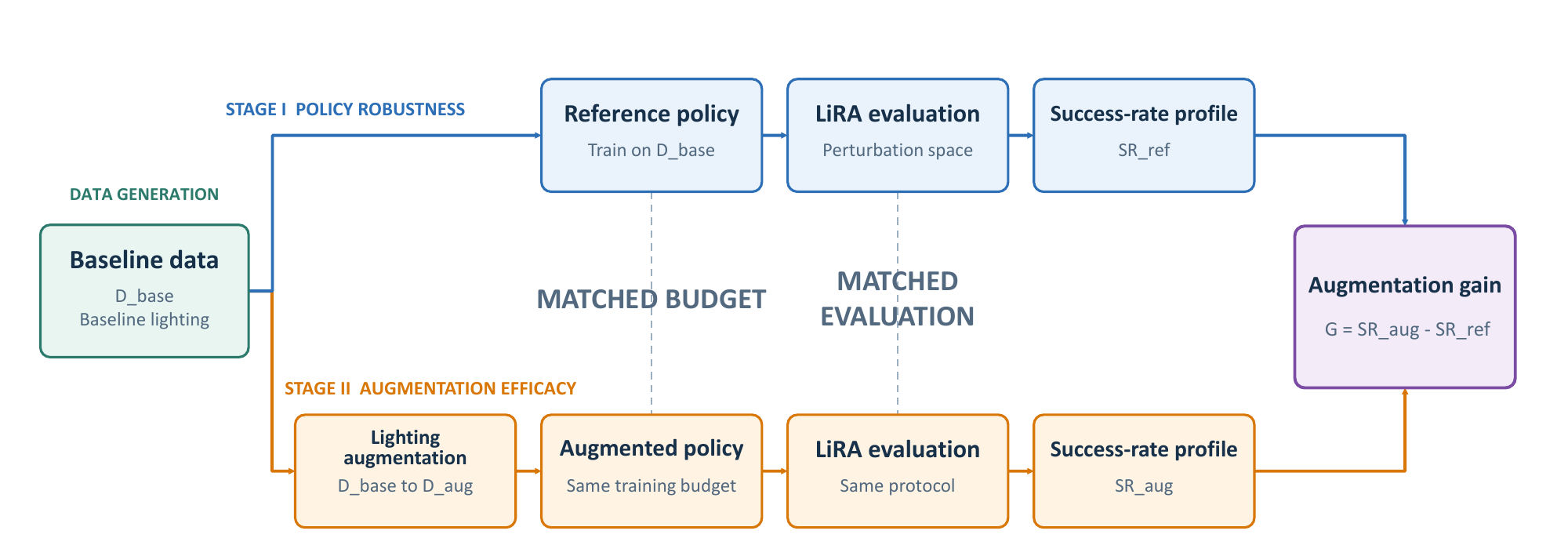}
  \caption{\textbf{Overview of LiRA-Bench.}
  Stage I trains a policy on demonstrations collected under baseline illumination and evaluates its robustness under controlled lighting perturbations. Stage II applies lighting augmentation under the same training budget and quantifies factor-level success-rate gains under matched lighting perturbations.}
  \label{fig:overview}
\end{figure*}

Vision-based robot policies have recently made substantial progress in multi-task manipulation and cross-embodiment transfer~\cite{kim2024openvla,ghosh2024octo,black2025pi05}. However, their performance is typically reported under fixed or controlled visual conditions. Although illumination changes in real-world environments do not alter task geometry or dynamics, they can substantially change shadows, reflections, and object appearance in RGB observations. Average success under a single reference illumination is therefore insufficient to characterize the reliability of policies in deployment.

Existing general-purpose manipulation benchmarks typically treat illumination as one of many distribution shifts, making it difficult to determine whether a policy is sensitive to color, direction, shadows, or highlights~\cite{fei2026liberoplus}. Lighting-focused studies such as RoboLight and VISER demonstrate the importance of illumination for robot learning and evaluation~\cite{jin2026robolight,zhu2026viser}, but a unified protocol covering factor-level robustness, perturbation severity, and training-time augmentation gains is still lacking. Similarly, lighting augmentation is commonly evaluated using aggregate success rates on a small set of target conditions~\cite{tobin2017domain,laskin2020rad,yarats2021drq}, which does not reveal which lighting factors it actually improves.

To this end, we present LiRA-Bench, a fine-grained illumination benchmark for robotic manipulation policies. As illustrated in Fig.~\ref{fig:overview}, LiRA-Bench comprises seven tasks, 31 single-factor appearance dimensions, nine compound lighting conditions, and three perturbation severities. Its two-stage protocol first measures policy degradation under different lighting factors and then compares policies trained with and without augmentation under matched training budgets to quantify factor-level success-rate gains.

Using a simulated PiPER robot, we evaluate $\pi_{0.5}$~\cite{black2025pi05}, OpenVLA~\cite{kim2024openvla}, and OpenVLA-OFT~\cite{kim2025openvlaoft} across seven tasks and further compare three classes of lighting augmentation: image-domain editing, simulator lighting randomization, and generative relighting. Our results reveal strong factor and task dependence: spatial lighting structures, including shadows, highlights, and light direction, generally cause greater degradation than global brightness changes, while sensitivity to color depends on task semantics. All three augmentation classes improve task success under some lighting conditions, but their gains are concentrated on variations covered during training and vary substantially across tasks. Further comparisons show that coarse lighting scores can mask severe factor-level failures and localized task success gains.

To summarize, our contributions are threefold:
\begin{itemize}
  \item We introduce a fine-grained illumination benchmark comprising single-factor dimensions, compound conditions, and multi-level perturbations.
  \item We propose a two-stage protocol that jointly evaluates policy illumination robustness and the gains from training-time lighting augmentation.
  \item We systematically evaluate three representative policies and three classes of lighting augmentation, revealing factor- and task-dependent sensitivities and gains while demonstrating the additional value of fine-grained diagnosis over coarse evaluation.
\end{itemize}
\section{Related work}
\label{sec:related_work}

Table~\ref{tab:benchmark-comparison} compares LiRA-Bench with
representative manipulation benchmarks and lighting-focused studies.

\begin{table*}[t]
  \centering
  \caption{
  \textbf{Comparison of general-purpose manipulation benchmarks,
  lighting-focused studies, and LiRA-Bench.}
  \cmark~denotes explicit support,
  \xmark~denotes that the capability is not provided,
  and \nmark~indicates that the criterion is outside the scope of the work.
  }
  \label{tab:benchmark-comparison}

  \small
  \setlength{\tabcolsep}{2pt}
  \renewcommand{\arraystretch}{1.18}

  \begin{tabularx}{\textwidth}{@{}l*{7}{Y}@{}}
    \toprule
    Work
    & \shortstack{Lighting\\perturbations}
    & \shortstack{Factor\\isolation}
    & \shortstack{Multi-\\level}
    & \shortstack{Compound\\factors}
    & \shortstack{Training-\\side eval.}
    & \shortstack{Factor-wise\\aug. gain}
    & \shortstack{Real\\robot} \\
    \midrule

    ManiSkill~\cite{gu2023maniskill2,tao2024maniskill3}
    & \xmark & \xmark & \xmark & \xmark
    & \nmark & \nmark & \xmark \\

    LIBERO-Plus~\cite{fei2026liberoplus}
    & \cmark & \cmark & \cmark & \xmark
    & \xmark & \xmark & \xmark \\

    SIMPLER~\cite{li2024simpler}
    & \xmark & \xmark & \xmark & \xmark
    & \nmark & \nmark & \cmark \\

    RoboDojo~\cite{chen2026robodojo}
    & \cmark & \xmark & \xmark & \xmark
    & \xmark & \xmark & \cmark \\

    \midrule

    RoboLight~\cite{jin2026robolight}
    & \cmark & \cmark & \xmark & \cmark
    & \cmark & \xmark & \cmark \\

    VISER~\cite{zhu2026viser}
    & \cmark & \xmark & \xmark & \xmark
    & \xmark & \xmark & \cmark \\

    \midrule

    \textbf{LiRA-Bench}
    & \cmark & \cmark & \cmark & \cmark
    & \cmark & \cmark & \cmark \\

    \bottomrule
  \end{tabularx}
\end{table*}

\subsection{Embodied manipulation benchmarks}

Generalist robot policies and vision--language--action models have advanced rapidly. Models such as $\pi_{0.5}$, OpenVLA, and OpenVLA-OFT show the potential to transfer across tasks, scenes, and robot embodiments~\cite{black2025pi05,kim2024openvla,kim2025openvlaoft}, while placing greater demands on comprehensive and reproducible evaluation. ManiSkill provides unified simulated environments spanning diverse skills, objects, and embodiments, and supports scalable evaluation through GPU-parallel physics and rendering~\cite{gu2023maniskill2,tao2024maniskill3}. LIBERO targets knowledge transfer in lifelong robot learning, while LIBERO-Plus further introduces progressive robustness tests covering camera, layout, language, lighting, and other factors~\cite{liu2023libero,fei2026liberoplus}. SIMPLER studies the correspondence between simulation-based evaluation and real-robot performance~\cite{li2024simpler}, whereas RoboDojo jointly evaluates multiple manipulation capabilities in simulation and on physical robots~\cite{chen2026robodojo}. These benchmarks focus on general manipulation ability, knowledge transfer, sim-to-real correspondence, or robustness to broad distribution shifts. In contrast, LiRA-Bench centers on illumination and provides attributable robustness diagnosis through factorized, multi-level perturbations and a two-stage protocol.

\subsection{Lighting and visual variation in robotics}

Vision-based manipulation policies are vulnerable to appearance shifts beyond the training distribution, yet illumination is rarely treated as an independent target of systematic evaluation. General-purpose benchmarks such as LIBERO-Plus and RoboDojo include lighting variations, but typically evaluate them alongside changes in camera, background, clutter, and object appearance, making it difficult to isolate the effects of specific illumination factors~\cite{fei2026liberoplus,chen2026robodojo}. The works most closely related to ours are RoboLight and VISER. RoboLight uses eight programmable RGB lights to collect real-robot manipulation data under varying colors, directions, and intensities, and exploits the linearity of light transport to synthesize training samples~\cite{jin2026robolight}. VISER uses high-quality PBR materials and photorealistic rendering to study how visual realism affects simulation-based evaluation and sim-to-real correspondence~\cite{zhu2026viser}. Unlike prior work centered on data collection or visual realism, LiRA-Bench systematically decomposes light sources, shadows, highlights, and material appearance, and quantifies policy performance changes across factors and perturbation severities.

\subsection{Data augmentation and domain randomization}

Data augmentation and domain randomization are widely used to improve the generalization of vision-based policies under distribution shifts, with diverse implementation strategies. RAD and DrQ improve vision-based control through image-space augmentations such as cropping, translation, and color transformations~\cite{laskin2020rad,yarats2021drq}, while Planckian Jitter simulates physically plausible chromatic shifts caused by changes in color temperature~\cite{zini2022planckian}. Another line of work directly modifies lights, materials, and scene appearance in simulation, ranging from classical sim-to-real domain randomization~\cite{tobin2017domain} to structured data-generation systems such as RoboTwin 2.0~\cite{chen2025robotwin2}. More recently, generative relighting has been used to broaden the illumination distribution of training data: Neural Gaffer and Diffusion Renderer support environment-map-conditioned scene relighting~\cite{jin2024neuralgaffer,liang2025diffusionrenderer}, while RoLight combines inverse rendering with video diffusion for robotic demonstration videos~\cite{jin2025rolight}. These methods typically report aggregate performance on specific tasks or target domains, making it difficult to identify which lighting factors account for their gains. LiRA-Bench compares different augmentation approaches under a unified training protocol and diagnoses the source and scope of their gains through factor-level evaluation.
\section{LiRA-Bench}
\label{sec:lira-bench}

\begin{figure*}[t]
    \centering
    \includegraphics[width=0.96\textwidth]
    {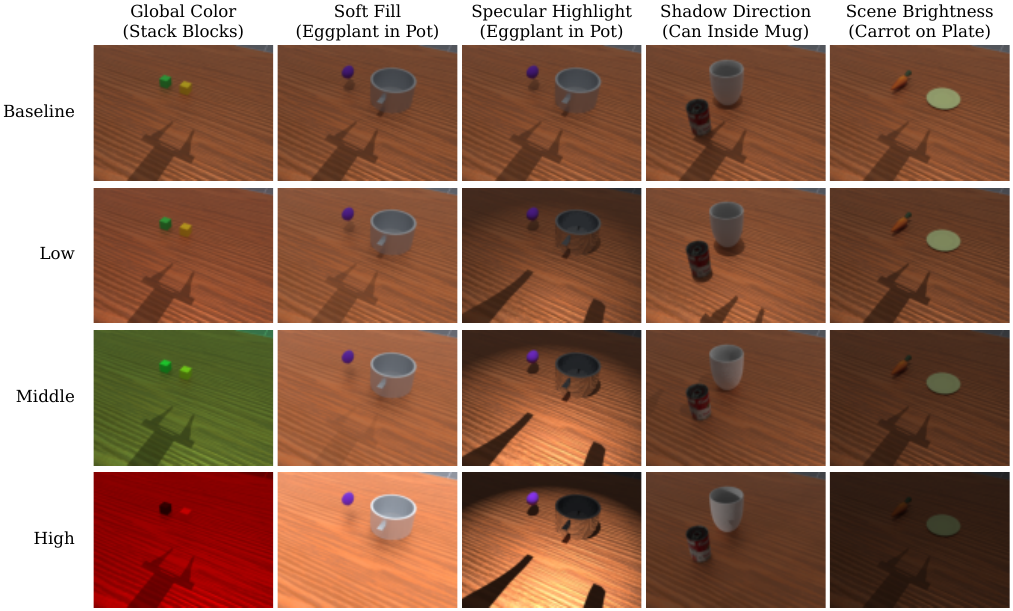}
    \caption{\textbf{Representative perturbations in LiRA-Bench.}
    Columns visualize five representative perturbation conditions using
    tasks that make their visual effects readily observable. Rows show
    the baseline condition followed by Low, Middle, and High magnitudes.
    Within each column, the task initialization and camera viewpoint are
    held fixed, allowing the visual effect of increasing perturbation
    magnitude to be directly compared.}
    \label{fig:perturbation_space}
\end{figure*}

LiRA-Bench is a fine-grained illumination benchmark for embodied manipulation policies. It comprises seven manipulation tasks, decomposes illumination and material appearance into 31 single-factor dimensions, and constructs nine compound lighting conditions with real-world semantics, each evaluated at three predefined perturbation severities. Its two-stage protocol evaluates policy robustness to lighting variations and the factor-level success-rate gains from lighting data augmentation under a unified training budget.

\subsection{Evaluation protocol}
\label{sec:evaluation-protocol}

LiRA-Bench follows a two-stage evaluation protocol. In Stage I, a policy is fine-tuned on demonstrations collected under baseline illumination. Its parameters are then fixed, and its performance degradation relative to the baseline is measured across lighting dimensions and perturbation severities. In Stage II, the lighting augmentation method under evaluation is applied to the base training set, and an augmented policy is trained using the same model architecture and training budget. Factor-level augmentation gains are quantified by comparing the success rates of the reference and augmented policies.

To isolate the effects of lighting variation, baseline and perturbed conditions are evaluated in pairs: the same random seed determines the task layout, robot initialization, and policy stochasticity, while only illumination or material appearance is changed. In Stage II, the reference and augmented policies use the same evaluation episodes, reducing confounding from task initialization and sampling randomness.

\subsection{Lighting perturbation space}
\label{sec:lighting-space}

LiRA-Bench uses a unified and reproducible baseline illumination as a neutral reference for all perturbations. We define 31 single-factor appearance dimensions: 27 lighting dimensions covering light type, intensity, color, direction, position, number, and spatial extent, and four material dimensions controlling roughness and metallicity. Material perturbations affect only rendered appearance, leaving object geometry and dynamics unchanged. Each dimension has \texttt{low}, \texttt{middle}, and \texttt{high} severities, defined a priori by prescribed parameter offsets from the baseline rather than post hoc from model performance.

Beyond single-factor dimensions, LiRA-Bench constructs nine compound conditions with real-world semantics: globally uniform illumination, multi-colored illumination, colored directional light, bright and dim scenes, hard shadows, soft fill, focused specular reflection, and broad diffuse reflection. These conditions combine related factors in a controlled manner to evaluate policy sensitivity to complete lighting phenomena rather than isolated low-level variables. Figure~\ref{fig:perturbation_space} visualizes representative conditions.

LiRA-Bench organizes the perturbations into three cumulative suites. The \texttt{required} suite contains seven core compound conditions, providing low-cost coverage of major lighting phenomena. The \texttt{important} suite adds 13 representative single-factor dimensions and the remaining two compound conditions for factor-level diagnosis, while the \texttt{extra} suite covers all 31 single-factor dimensions and nine compound conditions. All suites use the same three perturbation severities and paired evaluation protocol. Complete perturbation definitions, parameter ranges, and suite composition are provided in Appendix~A of the supplementary material.

\subsection{Evaluation tasks and asset pipeline}
\label{sec:evaluation-tasks-and-asset-pipeline}

We instantiate seven manipulation tasks in ManiSkill3/SAPIEN~\cite{tao2024maniskill3,xiang2020sapien}: \textit{Place Carrot on Plate}, \textit{Place Eggplant in Pot}, \textit{Place Spoon on Towel}, \textit{Stack Blocks}, \textit{Open Drawer}, \textit{Close Laptop}, and \textit{Place Can Inside Mug}. They span surface placement, placement into containers, object stacking, and articulated-object manipulation, with diverse object shapes, material appearances, occlusion relationships, and spatial constraints. The instruction for \textit{Stack Blocks} explicitly contains color semantics, while \textit{Open Drawer} and \textit{Close Laptop} require recognizing articulated states; the remaining tasks provide pick-and-place scenarios with diverse target objects and spatial relations. This task set supports both aggregate cross-task comparison and analysis of task-dependent lighting effects.

We develop an offline pipeline that standardizes asset orientation and scale, completes editable PBR materials, and generates collision proxies for ManiSkill. It provides simulation-ready assets with controllable appearance; details are
provided in Appendix~A of the supplementary material.

\subsection{Evaluation metrics}
\label{sec:evaluation-metrics}

Following established manipulation benchmarks~\cite{liu2023libero,li2024simpler,chen2026robodojo}, LiRA uses task success rate as its basic measure and pairs baseline and perturbed cases using the same layout seed and policy random state. We uniformly denote any single-factor or compound perturbation as a condition $c=(d,m)$, where $d$ is the evaluation dimension and $m$ is the perturbation magnitude. For a fixed policy $\pi$ and task $t$, let $y(\pi,t,c,s_i)\in\{0,1\}$ indicate whether the $i$-th case succeeds. The success rate under condition $c$ is
\begin{equation}
  \mathrm{SR}(c)=\frac{1}{N}\sum_{i=1}^{N}y(\pi,t,c,s_i),
  \label{eq:success-rates}
\end{equation}
where the baseline success rate is denoted by $\mathrm{SR}_0=\mathrm{SR}(c_0)$.

\paragraph{Stage I robustness.}
For each perturbed condition $c$, the absolute and relative performance drops are defined as
\begin{equation}
  \begin{aligned}
    \Delta_{\mathrm{abs}}(c)
      &= \mathrm{SR}_{0}-\mathrm{SR}(c), \\
    \Delta_{\mathrm{rel}}(c)
      &= \frac{\mathrm{SR}_{0}-\mathrm{SR}(c)}{\mathrm{SR}_{0}}.
  \end{aligned}
  \label{eq:robustness-degradation}
\end{equation}
$\Delta_{\mathrm{abs}}$ measures the actual success-rate loss in percentage points, whereas $\Delta_{\mathrm{rel}}$ measures the fraction of baseline capability lost and supports comparisons among policies with different baseline success rates. The relative drop is undefined when $\mathrm{SR}_0=0$.

\paragraph{Stage II augmentation gains.}
Let $r$ and $a$ denote the reference and augmented policies evaluated under the same protocol. For any condition $c$, the absolute and relative performance gains are defined as
\begin{equation}
  \begin{aligned}
    G_{\mathrm{abs}}(c)
      &= \mathrm{SR}_{a}(c)-\mathrm{SR}_{r}(c), \\
    G_{\mathrm{rel}}(c)
      &= \frac{\mathrm{SR}_{a}(c)-\mathrm{SR}_{r}(c)}{\mathrm{SR}_{r}(c)}.
  \end{aligned}
  \label{eq:augmentation-gains}
\end{equation}
$G_{\mathrm{abs}}$ measures the gain in success-rate points, whereas $G_{\mathrm{rel}}$ measures the proportional improvement over the reference policy. The relative gain is undefined when $\mathrm{SR}_{r}(c)=0$. We report gains under both the baseline and perturbed conditions, while analyses of factor interactions and the sources of augmentation gains are deferred to the experiments.
\section{Experiments}
\label{sec:experiments}

Building on LiRA-Bench, we evaluate three representative policies and three classes of lighting augmentation across seven tasks. We first analyze factor- and task-level illumination robustness, then quantify the gains from different augmentation methods, and finally assess the diagnostic value and real-world applicability of LiRA-Bench through comparisons with coarse lighting evaluation and real-robot experiments.

\subsection{Experimental setup}
\label{sec:experimental-setup}

We conduct simulated experiments on seven tasks in ManiSkill3/SAPIEN~\cite{tao2024maniskill3,xiang2020sapien} using the PiPER robot and SAPIEN's \texttt{rt} rendering mode. We evaluate three representative policies: $\pi_{0.5}$~\cite{black2025pi05}, OpenVLA~\cite{kim2024openvla}, and OpenVLA-OFT~\cite{kim2025openvlaoft}. Each policy is adapted using the same baseline-illumination demonstrations while retaining its model-specific preprocessing and optimization settings. For a given task, all policies and evaluation conditions share the same camera configuration, action interface, and success criterion.

Stage II compares three representative lighting augmentation approaches: image-space Planckian Jitter~\cite{zini2022planckian}, RoboTwin-style simulator lighting randomization~\cite{chen2025robotwin2}, and generative relighting with Diffusion Renderer~\cite{liang2025diffusionrenderer}. For each method and its unaugmented reference, we match model initialization, demonstration count, optimization budget, and evaluation episodes. All models are fine-tuned with LoRA~\cite{hu2021lora} on NVIDIA A100 GPUs. Complete task specifications and implementation details, including training hyperparameters, augmentation settings, and sample counts, are provided in Appendices~A and~B of the supplementary material.

\subsection{Stage I: Policy illumination robustness}
\label{sec:stage1}

\begin{figure*}[t]
    \centering
    \includegraphics[width=\textwidth]
    {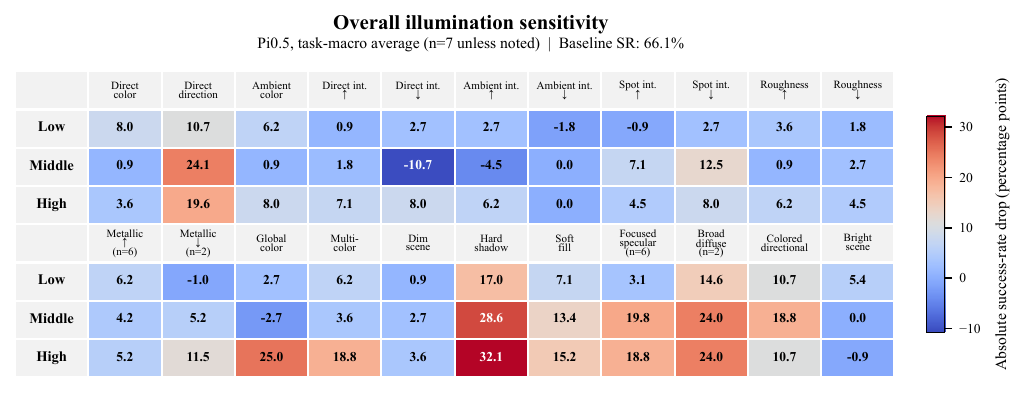}
    \caption{\textbf{Overall illumination sensitivity of $\pi_{0.5}$.}
    Each cell reports the absolute success-rate drop, in percentage
    points, relative to the task-specific baseline, macro-averaged
    across seven tasks. Red indicates greater degradation, while blue
    indicates smaller or negative degradation. For dimensions that are
    unavailable in some tasks, the number of available tasks is shown
    in the header. The mean baseline success rate is 66.1\%.}
    \label{fig:stage1_overall}
\end{figure*}

Stage I evaluates $\pi_{0.5}$, OpenVLA, and OpenVLA-OFT across seven tasks at the \texttt{low}, \texttt{middle}, and \texttt{high} severities of the \texttt{important} suite. We use $\pi_{0.5}$ as the primary policy and the other two policies to examine whether the observed patterns depend on a particular model.

Figure~\ref{fig:stage1_overall} shows the macro-averaged results of $\pi_{0.5}$ across seven tasks. Most single-factor and compound conditions reduce task success, and degradation generally increases with perturbation severity, although individual dimensions are not strictly monotonic. The effects are highly non-uniform: hard shadows and changes in direct-light direction cause the largest drops, while compound color changes also become influential at high severity. In contrast, isolated intensity changes and global brightening or dimming have relatively limited effects. These differences show that a single aggregate score cannot fully characterize the impact of lighting variations on policy performance.

The aggregate trend does not imply identical failure modes across tasks. For \textit{Place Spoon on Towel}, changes in direct-light direction and hard shadows cause large drops at middle and high severities. The instruction for \textit{Stack Blocks} explicitly contains color semantics, and the task exhibits greater sensitivity to color-related perturbations. The remaining tasks likewise show distinct factor-level sensitivity patterns, indicating that lighting effects depend on the visual cues required by each task.

LiRA-Bench further uses compound conditions to determine whether complete lighting phenomena produce effects beyond those of their constituent factors. We compare the absolute drop under each compound condition with the sum of the drops under its single-factor constituents. A small number of conditions, most notably hard shadows, exhibit stable excess degradation, suggesting that sharp cast-shadow boundaries and strong local contrast may create failure modes distinct from isolated changes in intensity or direction. Other compound conditions show no consistent excess degradation.

Baseline capability and illumination robustness also differ across policies. Under baseline illumination, the cross-task mean success rates of $\pi_{0.5}$, OpenVLA, and OpenVLA-OFT are 66.1\%, 78.3\%, and 79.2\%, respectively. Across the \texttt{important} suite, their mean absolute drops are 7.2, 15.0, and 8.1 percentage points, corresponding to relative drops of 12.2\%, 18.1\%, and 8.9\%. OpenVLA achieves higher baseline success than $\pi_{0.5}$ but suffers the largest lighting-induced degradation, whereas OpenVLA-OFT maintains high baseline capability with the lowest relative drop. Despite these differences, all three policies are more sensitive to spatial illumination structures such as shadows and light direction than to global brightness changes. Higher baseline capability therefore does not necessarily imply stronger illumination robustness, motivating separate reporting of baseline performance and factor-level degradation. Complete Stage-I results across tasks, policies, factors, and perturbation severities are provided in Appendix~C of the supplementary material.

\subsection{Stage II: Lighting augmentation effectiveness}
\label{sec:stage2}

\begin{figure}[t]
    \centering
    \includegraphics[width=\columnwidth]{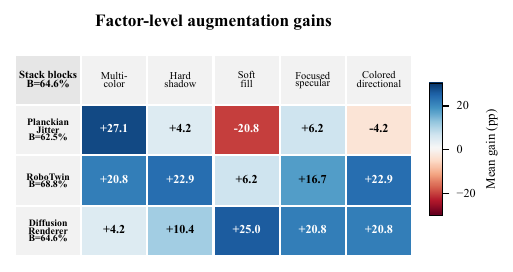}
    \caption{\textbf{Representative factor-level augmentation gains on \textit{Stack Blocks}.}
    Each cell reports the absolute success-rate gain over the unaugmented policy, averaged across Low, Middle, and High magnitudes. Blue denotes improvement and red denotes degradation. ``B'' gives the success rate under reference illumination. The five dimensions are representative; complete factor- and magnitude-specific results are provided in Appendix~D of the supplementary material.}
    \label{fig:stage2-factor-gains}
\end{figure}

Stage II selects three tasks with distinct visual and operational characteristics and compares three augmentation methods with different mechanisms: image-space Planckian Jitter, RoboTwin-style simulator lighting randomization, and generative relighting with Diffusion Renderer. Under a unified training and evaluation protocol, we analyze their effects on baseline task capability and factor-level success-rate gains.

Lighting augmentation can affect task success under both baseline and perturbed illumination. On \textit{Stack Blocks}, RoboTwin increases baseline success by 4.2 percentage points, Diffusion Renderer largely preserves it, and Planckian Jitter causes only a 2.1-point drop. In contrast, on \textit{Place Eggplant in Pot} and \textit{Place Spoon on Towel}, the baseline loss from Planckian Jitter is relatively limited, whereas RoboTwin and Diffusion Renderer cause drops of approximately 10.4--12.5 points. Augmentation effectiveness must therefore account for changes in baseline capability rather than only relative performance under perturbations.

Overall gains are strongly task-dependent. On \textit{Stack Blocks}, all three methods provide consistent improvements, with mean absolute gains ranging from 12.3 to 17.1 percentage points. On \textit{Place Eggplant in Pot}, Planckian Jitter and Diffusion Renderer improve performance by 11.1 and 10.2 points, respectively, whereas RoboTwin decreases mean performance by 3.8 points. In contrast, all three methods yield near-zero overall gains on \textit{Place Spoon on Towel}. An augmentation method that is effective on one task therefore does not necessarily transfer its benefits to another.

Figure~\ref{fig:stage2-factor-gains} further shows factor-level gains on \textit{Stack Blocks}. Planckian Jitter achieves its largest improvement under multi-colored illumination but degrades performance on shadow-related dimensions, illustrating the scope of image-space color-temperature augmentation. RoboTwin provides larger gains under hard shadows and colored directional lighting, consistent with its simulator-level light randomization. Diffusion Renderer performs better under soft fill and focused specular reflection and also improves colored directional lighting, matching the local lighting variations covered by its generative relighting process.

\subsection{Diagnostic value beyond coarse lighting evaluation}
\label{sec:fine-grained-diagnosis}

\begin{table}[t]
  \centering
  \caption{\textbf{Coarse versus factor-level diagnosis on
  \textit{Place Spoon on Towel}.}
  Values are absolute success-rate drops or gains in percentage points,
  averaged across perturbation severities.
  Global-only averages global color, bright scene, and dim scene,
  whereas coarse aggregate averages all conditions in the
  \texttt{important} suite.}
  \label{tab:coarse-vs-lira}

  \scriptsize
  \setlength{\tabcolsep}{2pt}
  \renewcommand{\arraystretch}{1.12}

  \begin{tabularx}{\columnwidth}
    {@{}>{\raggedright\arraybackslash}p{0.37\columnwidth}*{3}{Y}@{}}
    \toprule

    \multicolumn{4}{@{}l}{\textbf{(a) Stage I: policy degradation}} \\
    \addlinespace[2pt]
    Metric
    & $\pi_{0.5}$
    & OpenVLA
    & \shortstack{OpenVLA-OFT} \\
    \midrule
    Global-only drop
    & 8.3 & 10.4 & 5.6 \\
    Coarse aggregate drop
    & 18.9 & 25.8 & 15.6 \\
    Hard-shadow drop
    & 66.7 & 62.5 & 47.9 \\

    \midrule
    \multicolumn{4}{@{}l}{\textbf{(b) Stage II: augmentation gain}} \\
    \addlinespace[2pt]
    Metric
    & Planckian
    & RoboTwin
    & \shortstack{Diffusion\\Renderer} \\
    \midrule
    Overall gain
    & +1.0 & $-1.0$ & +1.8 \\
    Direct-direction gain
    & +12.5 & +20.8 & +22.9 \\
    Hard-shadow gain
    & +8.3 & +16.7 & +14.6 \\

    \bottomrule
  \end{tabularx}
\end{table}

Table~\ref{tab:coarse-vs-lira}(a) compares two coarse reporting schemes with LiRA's factor-level diagnosis using the same policy checkpoints and evaluation episodes. On \textit{Place Spoon on Towel}, the mean drops of $\pi_{0.5}$, OpenVLA, and OpenVLA-OFT under global color and brightness changes are only 8.3, 10.4, and 5.6 percentage points, respectively. Even when the entire \texttt{important} suite is aggregated into a single score, the corresponding drops are only 18.9, 25.8, and 15.6 points. In contrast, LiRA reveals hard-shadow drops of 66.7, 62.5, and 47.9 points. Testing only global changes therefore creates coverage blind spots, while averaging heterogeneous lighting conditions can mask severe factor-level failures.

A similar pattern appears in augmentation evaluation. As shown in Table~\ref{tab:coarse-vs-lira}(b), the overall gains of Planckian Jitter, RoboTwin, and Diffusion Renderer on this task are only +1.0, $-1.0$, and +1.8 percentage points, suggesting under coarse evaluation that these methods have little effect. Factor-level diagnosis instead reveals gains of 12.5, 20.8, and 22.9 points under direct-light direction changes, and 8.3, 16.7, and 14.6 points under hard shadows. These local improvements are offset by limited gains or degradation under other conditions. Aggregate scores therefore fail to reveal the scope of each augmentation method, whereas LiRA's factor-wise, stage-wise evaluation distinguishes whether a method is effective overall from what it specifically improves.

Although Table~\ref{tab:coarse-vs-lira} uses \textit{Place Spoon on Towel} as a representative case, the same qualitative pattern appears across additional tasks: coarse scores attenuate the largest factor-specific drops and obscure heterogeneous augmentation gains, although the affected factors and effect sizes remain task-dependent. Complete cross-task comparisons are provided in Appendix~E of the supplementary material.

\subsection{Real-world validation}
\label{sec:real-robot}

\begin{figure}[t]
    \centering
    \includegraphics[width=\columnwidth]
    {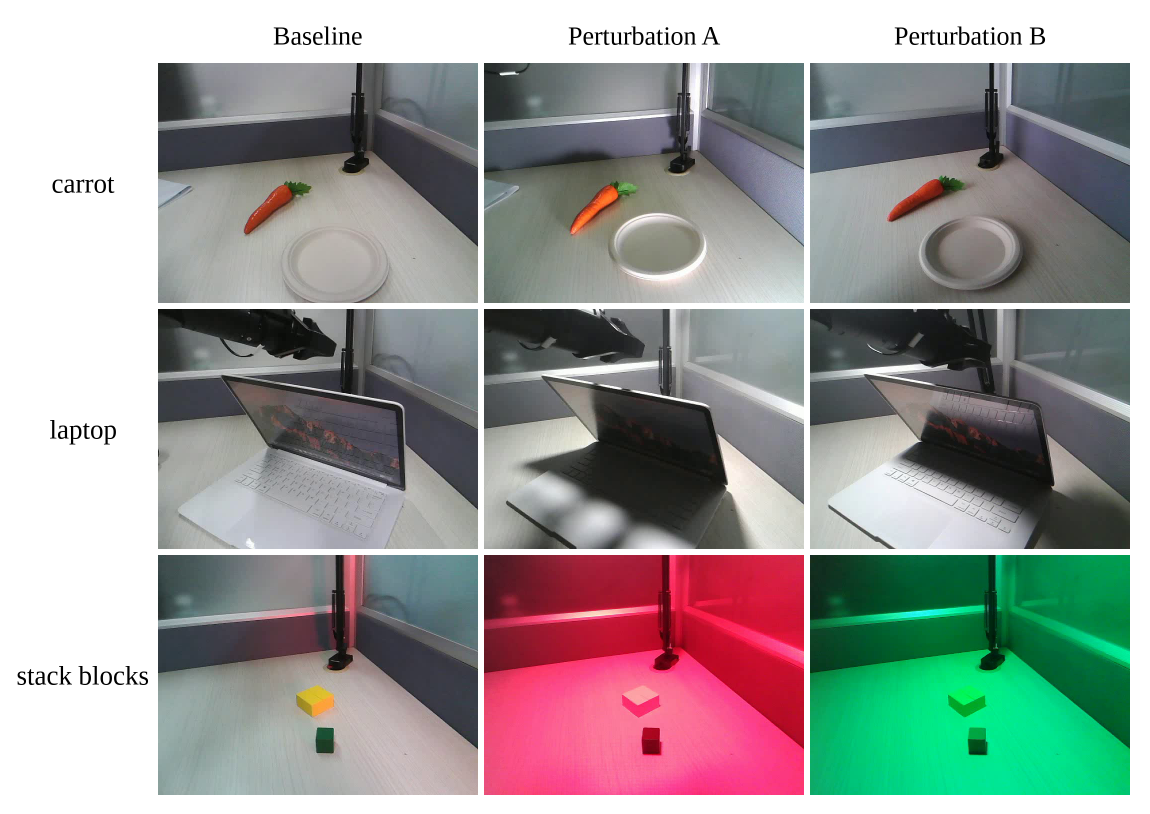}
    \caption{\textbf{Representative real-world conditions for LiRA-Bench.}
    We reproduce three tasks on PiPER and apply lighting perturbations corresponding to those used in simulation: brightness variations for \textit{Place Carrot on Plate}, shadow-direction changes for \textit{Close Laptop}, and global color shifts for \textit{Stack Blocks}.}
    \label{fig:real-scenes}
\end{figure}

We conduct real-robot experiments on the PiPER manipulator across three representative tasks: \textit{Place Carrot on Plate}, \textit{Close Laptop}, and \textit{Stack Blocks}. We select a controlled subset of lighting conditions that can be reliably reproduced in the physical workspace, including variations in global color, brightness, and shadow direction. Baseline and perturbed trials use matched object layouts and robot initial states whenever physically feasible. Figure~\ref{fig:real-scenes} shows these real-world experimental conditions.

For the real-robot experiments, we fine-tune $\pi_{0.5}$ using human-demonstrated trajectories collected on PiPER. We then deploy the model and manually record each trial outcome using task-success criteria that closely follow those used in simulation. The results in Table~\ref{tab:real-scenes} indicate that lighting perturbations affect the real-world task performance of $\pi_{0.5}$, with the magnitude of the effect varying across tasks. Additional details of the real-robot setup and evaluation protocol are provided in Appendix~F of the supplementary material.

\begin{table}[t]
  \centering
  \caption{
    \textbf{Real-world task success rates (\%) for $\pi_{0.5}$.} Each combination of task and lighting condition is evaluated over 30 trials. Lighting perturbations reduce success across all three tasks, with task-dependent effect sizes. Although the absolute success rates differ between simulation and the real world, they exhibit a consistent overall trend from baseline to perturbed conditions. Perturbations A and B correspond to the conditions shown in Figure~\ref{fig:real-scenes}.
  }
  \label{tab:real-scenes}

  \small
  \setlength{\tabcolsep}{2pt}
  \renewcommand{\arraystretch}{1.18}

  \begin{tabularx}{\columnwidth}
  {@{}>{\raggedright\arraybackslash}p{0.4\columnwidth}*{3}{Y}@{}}
  \toprule
  \shortstack[l]{Task / Lighting perturb.}
  & \shortstack{Baseline}
  & \shortstack{Perturb. A}
  & \shortstack{Perturb. B} \\
  \midrule

  \textit{Place Carrot on Plate}
  & 26.67 & 13.33 & 10.00 \\

  \textit{Close Laptop}
  & 73.33 & 56.67 & 36.67 \\

  \textit{Stack Blocks}
  & 16.67 & 6.67 & 3.33 \\
  
  \bottomrule
\end{tabularx}
\end{table}
\section{Discussion and limitations}
\label{sec:discussion-limitations}

\subsection{Key findings and implications}
\label{sec:key-findings}
LiRA-Bench targets attributable illumination failures rather than policy ranking by a single aggregate score. Across both stages, robustness and augmentation gains vary substantially across factors and tasks, while improvements under covered conditions may coincide with reduced baseline capability. Together with the coarse-evaluation comparison, these results motivate joint reporting of baseline capability, factor-level degradation, and factor-level augmentation gains.

\subsection{Task difficulty and statistical reliability}
\label{sec:task-difficulty-and-statistical-reliability}
Task difficulty and metric discriminability directly affect the validity of illumination robustness analysis. When a policy approaches perfect success under both baseline and most perturbed conditions, a binary success metric exhibits a ceiling effect and cannot reliably distinguish lighting conditions or augmentation methods. For example, several $\pi_{0.5}$ training configurations nearly saturate on \textit{Close Laptop}; we therefore retain the complete results but exclude this task from the primary Stage II comparison. On \textit{Open Drawer}, $\pi_{0.5}$ instead exhibits a non-monotonic pattern in which success under some conditions increases with perturbation severity. This may arise because particular perturbations improve visual observability or from statistical variation under a finite number of evaluation episodes, and thus cannot be interpreted directly as stronger illumination robustness. Complete results for these diagnostic cases are reported in Appendix~C of the supplementary material. Future versions will screen tasks for pronounced ceiling or floor effects, increase the number of random seeds and evaluation episodes, report confidence intervals, and incorporate continuous metrics such as completion time and trajectory efficiency to improve discriminability and statistical reliability.

\subsection{Simulation-to-reality gap}
\label{sec:sim-to-real-gap}
Controlled simulation isolates lighting factors and supports reproducible evaluation at scale, but cannot fully model real image formation, including automatic exposure, white balance, sensor noise, and complex indirect illumination. Our real-robot experiments show that lighting perturbations reduce performance across all three tasks, consistent with the overall trend observed in simulation. However, the limited task and lighting coverage is insufficient to establish a one-to-one correspondence between perturbation magnitudes or performance changes in simulation and reality. LiRA-Bench therefore supports controlled relative comparisons but cannot fully replace reliability validation under real deployment conditions.

\subsection{Evaluation scope}
\label{sec:evaluation-scope}
The current seven tasks primarily cover tabletop single-arm manipulation, the three policies do not represent all vision-based policy architectures, and physical evaluation is limited to the PiPER platform and a set of lighting conditions that can be reproduced reliably. Although the predefined single-factor and compound conditions cover major illumination phenomena, they cannot exhaust dynamic light sources, camera imaging processes, or nonlinear interactions among factors in real scenes. Future work will extend LiRA-Bench to additional tasks, policy architectures, and robot embodiments, incorporate dynamic illumination and more realistic camera models, and support community-contributed perturbation configurations. These extensions will retain a standardized core protocol to balance broader coverage with comparability across studies.
\section{Conclusion}
\label{sec:conclusion}

We present LiRA-Bench, a fine-grained benchmark for evaluating illumination robustness and lighting augmentation in vision-based robotic manipulation. Through controlled single-factor and compound perturbations, its two-stage protocol separately measures lighting-induced performance degradation and the factor-level gains from training-time augmentation. Across three policies, Stage I reveals strong factor- and task-dependent degradation: shadows and light direction are generally more disruptive than global brightness, while color sensitivity depends on task semantics. Stage II shows that augmentation gains are condition- and task-specific, do not transfer consistently across tasks, and may reduce baseline capability. Coarse lighting tests and aggregate scores can obscure severe failures and localized gains, whereas real-robot results reproduce the overall degradation trend. LiRA-Bench thus provides a unified and reproducible basis for diagnosing lighting failures, comparing augmentation methods, and developing more illumination-robust robotic policies.
\section*{LLM Usage Statement}

The design of LiRA-Bench, the experimental protocol, the main manuscript content, and the experimental analyses were developed by the authors. OpenAI Codex was used to assist with code implementation, language polishing and Chinese-to-English translation of the manuscript, literature search, and the generation of plotting scripts. All Codex-assisted code and plotting scripts were manually reviewed, and all retrieved literature and citations were verified by the authors. The authors take full responsibility for all experimental results, citations, code, analyses, and scientific claims in this work.

{
    \small
    \bibliographystyle{ieeenat_fullname}
    \bibliography{main}
}

\end{document}